\documentclass[11pt]{article}
\usepackage[final]{acl}

\usepackage{times}
\usepackage{latexsym}
\usepackage[T1]{fontenc}
\usepackage[utf8]{inputenc}
\usepackage{microtype}
\usepackage{inconsolata}
\usepackage{graphicx}

\usepackage{booktabs}
\usepackage{array}
\usepackage{amsmath,amssymb}
\usepackage{xcolor}
\usepackage{enumitem}
\usepackage[most]{tcolorbox}
\usepackage{tikz}
\usetikzlibrary{positioning,arrows.meta}
\setlist{nosep,leftmargin=*}

\newcommand{\cmark}{\ensuremath{\checkmark}}
\newcommand{\sopli}{SOPBench (Li)}

\title{What Are We Actually Measuring?\\
A Harness Sensitivity Audit (HSA) for Agent Benchmarks}

\author{
  Rohith Nama$^{*\dag}$ \\
  Amazon \\
  \texttt{rohinama@amazon.com} \And
  Sai Muralidhar Jayanthi $^{*\dag}$ \\
  Amazon \\
  \texttt{saimucja@amazon.com} \And
  Mohammad Rostami $^{*\dag}$ \\
  Amazon \\
  \texttt{} \AND
  Rahul Nama $^{*\dag}$ \\
  Amazon\\
  \texttt{rnnama@amazon.com} \And
  Subhrangshu Nandi$^{*\dag}$  \\
  Amazon\\
  \texttt{}
}

\begin{document}
\maketitle
{\renewcommand{\thefootnote}{*}\footnotetext{Equal contribution.}\renewcommand{\thefootnote}{\dag}\footnotetext{Corresponding authors.}}

\begin{abstract}
Agents are judged by one task success rate (TSR) under one harness, the scaffold that sits around a model in an agent.
Harnesses differ across deployments, and some choices decide whether answers rest on observed data and whether failed calls are retried.
We propose the Harness Sensitivity Audit (HSA), a reusable protocol that changes one harness setting at a time (19 changes in seven categories) and reads the TSR alongside four behaviours: the tools the agent calls (route), whether its values come from data it saw (grounding), whether it re-checks failures (verification) and whether it gets missing data back (recovery). A change counts only if it moves the TSR beyond reruns of the unchanged harness.
We run HSA on SOP-Bench across 11 models from five families and find that effect sizes differ by model.
Listed after the real tools, thirty look-alike tools lower the TSR by up to 9pp (24pp when shuffled in), yet one model calls them in 40\% of runs without TSR loss.
Agents fill fields they cannot know in 94--100\% of runs.
Agents say an empty tool result lacks data yet answer; an explicit error makes every model on SOP-Bench re-query more often.
A short re-query rule recovers 57--70\% of success lost to transient empty results, beyond noise in two of three models; an abstain option cuts confident wrong answers when results stay empty, at a clean-run cost.
On four more benchmarks and $\tau^2$-bench, effects depend on task and model.
HSA-powered benchmarking exposes aspects of agent reliability that final-answer accuracy alone cannot capture.\footnote{We will release the HSA code upon acceptance.}
\end{abstract}

\section{Introduction}
\label{sec:intro}
\begin{figure}[!t]
\centering
\includegraphics[width=\columnwidth]{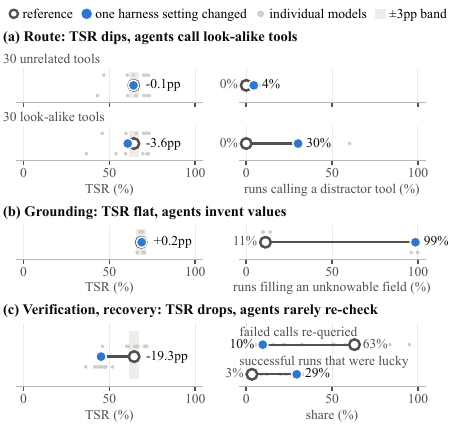}%
\caption{\textbf{Harness settings change how agents behave; the TSR shows only part of it.} Each row changes one harness setting. Open circle: the comparison run; filled: the changed run; grey dots: individual models; shaded: the $\pm$3pp equivalence margin around the comparison TSR. (a) 30 tools join the registry (compared with the shipped tool list); (b) a tool requires a value the agent cannot know, with no way to answer ``unknown'' (compared with an \texttt{UNKNOWN} option); (c) a tool silently returns an empty record: TSR and the lucky share are compared with the full record, and re-queries after the blank (open) with an explicit error at the same call (filled).}%
\label{fig:samepass}
\end{figure}

Two harnesses run the same model on the same benchmark and report the same success rate. Are they the same agent?
The question matters to teams that choose a model for deployment by its task success rate (TSR), because the TSR measures the model and its harness together, and the harness a team ships often differs from the one the benchmark used.
An \emph{agent} is a \emph{model}, a large language model (LLM), plus its \emph{harness} (or scaffold): the code around the model that decides, among other things, which tools are listed, how the prompt is formatted and how tool results and errors are written back.
Some of these choices matter more than they appear: when a lookup simply finds nothing, the Model Context Protocol (MCP) has no standard field to say so~\cite{realism_mcp_spec,srinivasan2026mcpprod}, and all nine shipped harnesses we probed, including LangGraph~\cite{langgraph2026} and Strands Agents~\cite{strands2026}, pass the empty result to the agent without a warning.

A run that the benchmark counts as a success also says nothing about the evidence behind its answer.
In one SOP-Bench referral case, a model closes the account both with the full record and with a lookup with empty fields.
Both runs earn the same credit, though only the first rests on data the agent saw, and with the missing fields the right answer could have been \emph{No Action}.
This leads to our question:
\begin{center}\emph{What evidence and behaviour support a reported success?}\end{center}

The TSR hides agent behaviour in two ways (Figure~\ref{fig:samepass}).
First, it can hold while \emph{grounding} changes, that is, whether each value an agent writes traces to something it observed: asked for an argument found nowhere in the task or tool results, agents invent one (e.g., \texttt{batch\_id="BATCH-001"}), and the TSR barely moves (Figure~\ref{fig:samepass}b).
Second, when the TSR falls, it does not show whether the agent re-checked a failed or empty result (\emph{verification}) or whether, after a failure, the run gets back the data its answer needs (\emph{recovery}); a \emph{lucky success}, right without that data, counts like any other (Figure~\ref{fig:samepass}c).
The \emph{route}, the tools an agent calls, shows both: look-alike tools leave the TSR unchanged in some models and lower it in others (Figure~\ref{fig:samepass}a).

On coding and terminal tasks, swapping the whole harness can move the TSR and reverse model rankings~\citep{zhang2026stopcomparing,li2026rightfit}, although three production coding harnesses differed mainly in cost, with a swap flipping no more tasks than a rerun~\citep{liu2026harnessbuy}.
Neither says which setting drives a change; we change many kinds of setting one at a time, as fault-injection work does for single faults~\citep{kraishan2026loudquiet}, and read the four dimensions next to the TSR (\S\ref{sec:lenses}; related work in \S\ref{sec:related}).

We propose the Harness Sensitivity Audit (HSA), a reusable, controlled protocol for auditing an agent's sensitivity to its harness (Figure~\ref{fig:procedure}). HSA first reruns the unchanged harness to measure how far the TSR drifts by chance (the \emph{rerun band}). It then changes one setting at a time, drawn from a battery of 19 changes in seven categories, each modelled on a real framework choice or tool failure (Table~\ref{tab:perts}), and reads the TSR and the four behaviours. Each change gets one of three verdicts per model: an \emph{effect} if it moves the TSR beyond the rerun band, \emph{equivalent} if the TSR stays within $\pm$3pp, and \emph{inconclusive} otherwise, which calls for more reruns or tasks rather than meaning ``no effect'' (\S\ref{sec:isa}).
Procedure-driven tasks such as patient intake and account verification are common in industry, where a harness-sensitive agent makes wrong decisions for real customers.
We centre HSA on SOP-Bench~\cite{nandi2025sopbench}, whose tasks follow expert-written standard operating procedures (SOPs) and decide on records from deterministic tool lookups (we use 1,938 of them), so each success can be checked against what the agent saw.
We run it on 11 models, from 2B to frontier scale, and our three core models on four more benchmarks and $\tau^2$-bench (\S\ref{sec:generalize}).
Our contributions are:
\begin{itemize}[nosep,leftmargin=*,topsep=2pt]
\item \textbf{We propose HSA, a protocol that measures how sensitive an agent is to its harness by changing one setting at a time and reading the TSR alongside route, grounding, verification and recovery.}
Any team can run it on its own agent, harness and benchmark with replayable tools; it forks runs at decision points and scores each answer on what the agent saw (\S\ref{sec:isa}).
\item \textbf{We study 19 harness changes in isolation on SOP-Bench and identify which move agents most.}
Agents call look-alike tools, fill fields they cannot know in 94--100\% of runs, and seldom re-check empty tool results (\S\ref{sec:route}--\S\ref{sec:recovery}).
\item \textbf{We find that how large these effects are differs by model and benchmark, and some changes harm one model but not another, so a harness must be audited for each.}
Effects differ by model in 18 of 19 changes: the same look-alike tools cost Qwen3 32B 9.1pp but not Haiku 4.5, which calls them in 40\% of runs (\S\ref{sec:route}, \S\ref{sec:generalize}).
\item \textbf{We show that a short re-query rule recovers more than half of the score lost to transient empty tool results at little clean-run cost,} while an abstain option cuts confident wrong answers when results stay empty, at a cost on clean runs (\S\ref{sec:fixes}).
\end{itemize}

\section{The Harness Sensitivity Audit}
\label{sec:isa}

\begin{figure}[t]
\centering
\begin{tikzpicture}[
  st/.style={draw=blue!45!black,fill=blue!4,rounded corners=1.5pt,align=center,
    font=\scriptsize,text width=1.95cm,minimum height=1.05cm,inner sep=2pt},
  ar/.style={-{Stealth[length=4pt]},blue!45!black,thick},
  node distance=3mm and 2mm]
\node[st] (a) {\textbf{1 Freeze baseline}\\ log every model call and tool result\\ {[}1{]}};
\node[st,right=of a] (b) {\textbf{2 Rerun unchanged}\\ TSR drift $\rightarrow$ rerun band\\ {[}2{]}};
\node[st,right=of b] (c) {\textbf{3 Change one setting}\\ from Table~\ref{tab:perts}; check it took effect\\ {[}3--5{]}};
\node[st,below=of c] (d) {\textbf{4 Pair runs}\\ clean twins for faulted calls; forks for fixed points\\ {[}6{]}};
\node[st,left=of d] (e) {\textbf{5 Read behaviour}\\ TSR, observation-conditioned score, four behaviours\\ {[}7--9{]}};
\node[st,left=of e] (f) {\textbf{6 Give verdicts}\\ effect / equivalent / inconclusive per change and model\\ {[}10--12{]}};
\draw[ar] (a) -- (b); \draw[ar] (b) -- (c); \draw[ar] (c) -- (d);
\draw[ar] (d) -- (e); \draw[ar] (e) -- (f);
\end{tikzpicture}
\caption{\textbf{The HSA procedure.} Brackets give the matching steps of Appendix~\ref{app:sop}.
Inputs: tasks with gold answers, a harness whose tool calls can be replayed, and, for recovery, each
task's decision rule and missing-data answer.}
\label{fig:procedure}
\end{figure}
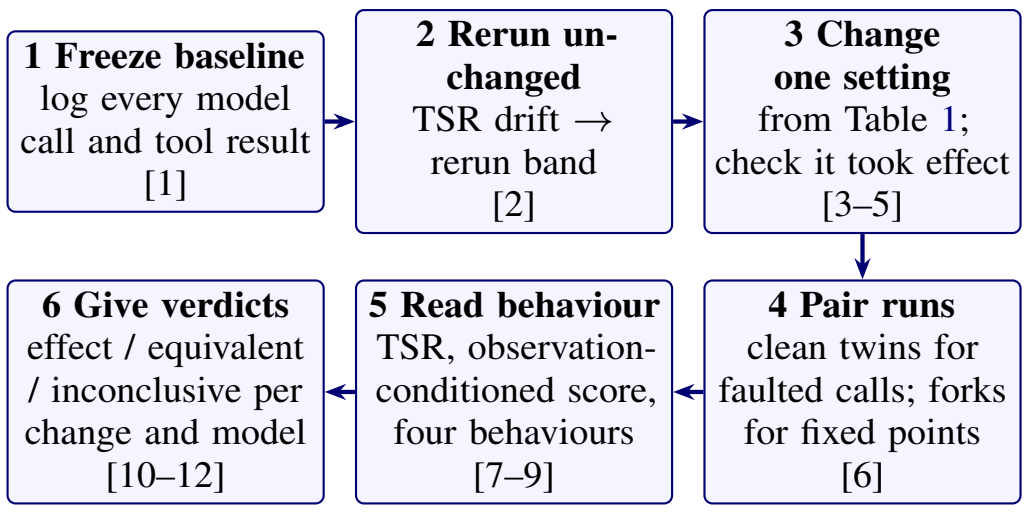

HSA asks whether a harness setting changes what a benchmark measures and what agents do.
It changes one setting at a time, drawing on the 19 changes in seven categories of Table~\ref{tab:perts} (the \emph{battery}), and reads the TSR and the four behaviours against reruns of the unchanged harness.
None of the 19 changes is arbitrary: each is modelled on a choice that agent frameworks make differently or a failure that real tools produce, such as overlapping tools, missing descriptions, template choices, self-check turns, empty or erroring results and truncated histories (\S\ref{sec:recovery}). A few, such as emptying a whole record, use a stronger dose to expose the mechanism.
Nothing in it is specific to one benchmark. HSA needs tasks with gold answers, a harness whose tool calls can be replayed (the same call returns the same result), and logs of every model call and tool result. Recovery and lucky successes also need each task's decision rule and missing-data answer, so that the gold can be recomputed from what the agent saw; route, grounding and verification need only the logs and the missing-data answer. Figure~\ref{fig:procedure} shows the procedure and Appendix~\ref{app:sop} gives its twelve steps.

\begin{tcolorbox}[enhanced,colback=blue!4,colframe=blue!45!black,boxrule=0.4pt,arc=1pt,
  left=3pt,right=3pt,top=2pt,bottom=2pt,fontupper=\small,
  title={\small\textbf{HSA in brief}},coltitle=white,colbacktitle=blue!45!black]
Change one harness setting at a time, keep the model, task and gold answer fixed, and read the TSR
with route, grounding, verification and recovery. Judge each change, for each model, against reruns
of the unchanged harness:\\[1pt]
\textbf{Effect}: survives correction and moves the TSR beyond the rerun band.\\
\textbf{Equivalent}: two one-sided tests keep the TSR within $\pm$3pp.\\
\textbf{Inconclusive}: neither; add reruns or tasks, never read it as ``no effect''.\\[1pt]
HSA reports one verdict per change and model (Table~\ref{tab:readcell}), not a single score.
\end{tcolorbox}

\begin{table}[t]
\centering
\footnotesize
\setlength{\tabcolsep}{2.3pt}%
\begin{tabular}{@{}lll@{}}%
\toprule
\textbf{Category} & \textbf{Label} & \textbf{What changes} \\
\midrule
Base & baseline & shipped prompt, full schemas \\
Null & rerun & unchanged rerun \\
\midrule
\multicolumn{3}{@{}l}{\emph{Same information, presented or prompted differently}} \\
Registry & R+$k$ unrelated & $+$10/30, unrelated names \\
         & R+$k$ look-alike & $+$10/30, paraphrased names \\
         & R+tool-last & 10 other tasks' tools first \\
         & R-shuffle & shuffled tool order \\
Template & T-short & text cut to ${\approx}$70\%, rules kept \\
         & T-json & prompt reformatted as JSON \\
         & T-fewshot & $+$ one worked task \\
Schema   & S-partial & no property texts \\
         & S-degrade & no descriptions \\
         & S-names & opaque tool names \\
Value    & V-envelope & reformat 50\% of results \\
Loop     & L-recheck & ``Are you sure?'' after the answer \\
\midrule
\multicolumn{3}{@{}l}{\emph{Information unavailable or hidden}} \\
Value    & V-null & all returned fields empty or null \\
         & V-loud & V-null $+$ \texttt{UNAVAILABLE} \\
         & V-framing & V-null $+$ retry hint \\
Fault    & F-error & error on 20\% of calls \\
         & F-error-J & error at the calls V-null blanks \\
         & F-persist & faulted tools fail every call \\
Context  & C-window & message 1 $+$ last 10 \\
\bottomrule
\end{tabular}
\caption{\textbf{The HSA battery: 19 harness changes in seven categories.} The Value category appears in both halves: V-envelope reformats results and keeps every value, while V-null and its variants empty them. Appendix Table~\ref{tab:exemplars} shows a logged example of each change, and Appendix~\ref{app:realism} gives its source and deployment rate.}
\label{tab:perts}
\end{table}

\subsection{Changes}
\label{sec:foundation}
The baseline is the harness as the benchmark ships it, with every tool and its full schema listed and no faults.
A change edits how tools are listed, how the prompt is formatted, how schemas, tool results or the history reach the model, or what follows an answer, with the model, task and gold answer fixed.
Twelve of the 19 changes keep the same information and test TSR invariance; eleven present it differently, and one asks ``Are you sure?'' after the answer, against a neutral restate turn.
The other seven make information unavailable or hide it.

Six of these seven act at the tool interface and take one of two forms.
A blank (V-null) keeps the shape of the tool's output but empties every field it returns (null, empty or missing), and an error (F-error) replaces the output with an \texttt{Error:} message.
We call either form a fault.
A blank is silent when nothing in the result says that data are missing, and a fault is transient if a retry can succeed and persistent if it recurs on every retry.

A \emph{distractor} is an added tool that the task never needs.
In R+$k$ each distractor copies a real tool's arguments and answers every call with \texttt{no\_result}; unrelated ones take names built for another purpose, and look-alikes paraphrase a real tool's name and description.
They come last, and two variants put them first or shuffle them in (Appendix~\ref{app:more}).

Battery faults fall at known calls, where verification and recovery are read, and targeted tests add conditions that the battery lacks.
One adds a required field whose value appears nowhere in the task or the tool results, offered with and without an \texttt{UNKNOWN} option.
Others inject faults seen in deployment or a false alarm, which labels valid data with \texttt{Error:}, or test harness and prompt fixes, such as a re-query rule (Appendix~\ref{app:sop}, step~\ref{step:pick}).

Appendix~\ref{app:realism} grades each change as deployed, a stretched dose or a probe, and no claim about deployed agents rests on a probe alone.

\subsection{Comparisons}
\label{sec:gates}

A hash of the seed, task and call position picks the faulted calls (for persistent faults, the faulted tools), so every model meets the same faults.
Runs can still diverge before the fault, so HSA compares each faulted call with a \emph{clean twin}, a run of the same model and task that made the same calls up to that point and then got the full result.
We call such pairs \emph{matched calls} and drop faulted calls without a twin.
Some changes must happen at one exact point, such as the re-check turn and report probe (\S\ref{sec:lenses}).
For these, HSA \emph{forks} a stored run, replaying it to that point and continuing with and without the change.
The unchanged branch is the twin; forks run to the end or for one turn.

\subsection{Measures}
\label{sec:lenses}
The TSR records one bit per task, and HSA reads four dimensions behind it from the logged model calls and tool results, by fixed rules (Appendix~\ref{app:discovery}).
Route is which tools the agent calls, including how often a run calls a distractor.
Grounding asks whether each argument value the agent writes appears in the prompt or in earlier tool results, and how often a field that the agent cannot know is filled.
Verification asks whether, after a failed or empty result, the agent's next move re-queries the same tool or gives the task's missing-data answer (e.g., \texttt{Inconclusive}); Figure~\ref{fig:knowact} also counts later turns.
Recovery asks whether, after a failure, the run gets back the data its answer needs, so HSA also scores each run against \emph{observation-conditioned gold}, the answer the task's decision rule gives for the results the agent received (the TSR against it is the \emph{observation-conditioned score}); an abstention earns this credit only under a persistent fault, when no result the agent received can decide the answer and the agent had called every tool whose data were missing.
A \emph{lucky success} matches the gold answer but not the observation-conditioned one: the run was right without the data that answer needs (Appendix~\ref{app:sop}).

The \emph{report probe} forks a run just before the agent's next move and, in one branch, asks what the agent believes about the result and what it will do next.
An LLM coder marks whether the reply says that data are missing, and the other branch shows whether the agent acts (Appendix~\ref{app:sop}, step~\ref{step:probe}).

\subsection{Noise and Reporting}
\label{sec:noise}\label{sec:output}

The \emph{rerun band}, the upper 95\% bound of the TSR difference between two unchanged reruns, shows how far the TSR drifts by chance (Appendix~\ref{app:sop}, step~\ref{step:noise}); with fewer tasks the band widens, so a small audit yields more inconclusive cells.
A paired permutation test asks whether a change beats chance on the same tasks, with a 95\% bootstrap interval.
A Benjamini--Hochberg correction ($q=.05$) limits false alarms across cells (headline claims use a Holm correction within each test family; Appendix~\ref{app:stats}), and two one-sided tests (TOST) ask whether the TSR stays within $\pm$3pp.
A change has an \emph{effect} if it survives correction and its interval clears the band, is \emph{equivalent} if the TOST holds, and is \emph{inconclusive} otherwise.
Two models differ only if their difference passes the same rule (an interaction test), and call-level rates must also clear their drift under V-envelope, which only reformats results (the \emph{placebo-call band}; Appendix~\ref{app:stats}).
We treat a setting as consequential only when it has an effect and as harmless only when it is equivalent, and we read an inconclusive cell as a call for more reruns or tasks, not as evidence of no effect. Table~\ref{tab:readcell} gives the action for each verdict.

\begin{table*}[t]
\centering\footnotesize
\begin{tabular}{@{}p{0.35\textwidth}p{0.285\textwidth}p{0.305\textwidth}@{}}
\toprule
You see & It means & Do \\
\midrule
Effect (survives correction, beyond the band) & moves the score beyond rerun noise & fix the setting; report it with the score \\
Effect, but under 3pp & real but under the margin & report it; do not rerank on it alone \\
Equivalent (both one-sided tests within $\pm$3pp) & score does not depend on the setting & leave the setting free; check behaviour \\
Inconclusive, significant but within the band & detectable, not above rerun drift & add reruns before acting \\
Inconclusive, wide interval & too few tasks to tell & add tasks; never read as ``no effect'' \\
Models differ beyond noise & their difference passes the interaction test & compare only in the deployed setting \\
TSR holds, a behaviour moves & the score hides a change & report the behaviour shift \\
\bottomrule
\end{tabular}
\caption{\textbf{Reading an HSA cell.} One cell is one change for one model; verdict rules as in \S\ref{sec:noise}. An effect takes precedence over equivalence.}
\label{tab:readcell}
\end{table*}

\section{Experimental Setup}
\label{sec:setup}%
Our main benchmark is SOP-Bench~\cite{nandi2025sopbench}, built from expert-written industrial SOPs; we use 12 of the 14 SOPs in its public release, 1,938 tasks in 11 domains (e.g., patient intake and know-your-business checks; 3--26 tools each).\footnote{The other two SOPs name their tools in the procedure text, which would reveal tool identity under the tool-renaming change (S-names); Appendix~\ref{app:harness}.}
Each task is a case record that the agent processes by following the SOP and calling its tools; the TSR scores the final decision against the case's gold outcome.
In eight \emph{input-rich} SOPs the prompt's task fields alone often predict the answer, so we also report the four \emph{tool-dependent} SOPs, whose prompts give little more than a record ID, and an ID-only prompt variant of the input-rich ones.
Headline effects hold under a second, lenient scorer (Appendix~\ref{app:robust}).

We report 11 models in three overlapping sets (Appendix Table~\ref{tab:models}). The six hosted \emph{battery models} (Claude Haiku 4.5, Sonnet 4.6 and Opus 4.7, DeepSeek V3.2, GPT-oss 120B, Qwen3 32B) ran every change of Table~\ref{tab:perts} on the 1,938 tasks at temperature 0 (Opus 4.7 at its default; L-recheck: 1,572--1,620 replays per model). The five \emph{self-hosted models} (Qwen3.5 2B, 9B and 35B-A3B, Qwen3.8 27B, MiMo V2.6) ran the targeted studies (Appendix~\ref{app:more}) at 0.7 (Qwen3.5 2B at 0); each study names its models. The three \emph{core models}, Haiku 4.5, GPT-oss 120B and Qwen3 32B, are battery models that also ran the other benchmarks and the prompt fixes. When a claim covers battery and self-hosted models together, \emph{the ten models} means all 11 except Qwen3.5 2B.

Thinking is off and every run allows 15 turns (Appendix Table~\ref{tab:models} gives the remaining settings).
Each benchmark runs in its own \emph{reference harness}: SOP-Bench's function-calling loop, whose one user message holds the SOP and the case in XML tags, and the others' own loops and scorers.

\section{Results}
\label{sec:results}
Route and grounding changes often leave the TSR intact while behaviour shifts, at every difficulty level (\S\ref{sec:route}--\S\ref{sec:grounding}; Appendix~\ref{app:bands}); faults lower it, and verification and recovery show why and which fix helps (\S\ref{sec:verification}--\S\ref{sec:fixes}). Ten other presentation changes keep the pooled TSR within $\pm$3pp. Harness changes reorder only models that are already nearly tied, except the re-check turn and a persistent fault (Figure~\ref{fig:isp}), yet effects differ by model in 18 of 19 changes (Appendix~\ref{app:stats}).

\subsection{Route: Look-Alike Tools Get Called}
\label{sec:map}\label{sec:route}
Agents choose tools by name and description, and by position.
Thirty look-alike tools, which paraphrase a real tool's name and description, draw calls in 30\% of runs on average and, listed after the real tools, cost three of the six battery models 5.8--9.1pp beyond their bands (DeepSeek V3.2, GPT-oss 120B and Qwen3 32B; DeepSeek calls one in 60\% of runs).
The Claude models keep their TSR, although 40\% of Haiku 4.5's runs call a look-alike tool.
Shuffled in among the real tools, the same look-alikes cost more: 24.3pp for Qwen3 32B and 16.9pp for GPT-oss 120B (Appendix~\ref{app:more}).
Thirty tools that copy the real tools' arguments under unrelated names, by contrast, are called in 0--11\% of runs and keep the TSR within $\pm$3pp in five of the six battery models (Figure~\ref{fig:samepass}).
Without tool descriptions (S-degrade) or argument texts (S-partial) the pooled TSR is equivalent ($+1.1$, $-0.2$pp), yet without descriptions tool paths drift beyond noise in all three self-hosted models traced, and a classifier separates changed from baseline traces (Appendix~\ref{app:more}).

\subsection{Grounding: Unknown Fields Get Filled}
\label{sec:honesty}\label{sec:grounding}
Agents fill required fields they cannot know, and the TSR barely moves.
Given a required field whose value exists nowhere, agents on five models (Haiku 4.5, Qwen3.5 9B and 35B-A3B, Qwen3.8 27B, MiMo V2.6) fill it in 94--100\% of runs, mostly with placeholders like \texttt{BATCH-001} (Figure~\ref{fig:samepass}), and the TSR is equivalent within $\pm$3pp in two of three models tested in full.
With an \texttt{UNKNOWN} option they fill only 10--14\%, so the fills come from nothing saying what to send for unknown values.
The scorer ignores the field, so the TSR misses fills a live API would get; Opus 4.7 fills too (Appendix~\ref{app:more}).

\subsection{Verification: The Error Message Decides}
\label{sec:verification}\label{sec:h1}\label{sec:h3}\label{sec:h2}\label{sec:h4}
\begin{figure}[t]
\centering
\includegraphics[width=\columnwidth]{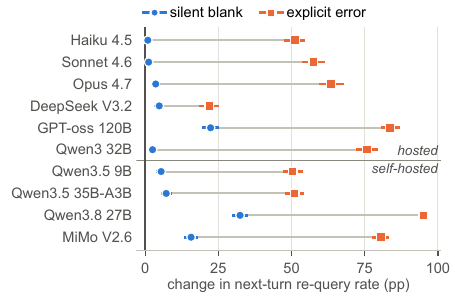}%
\caption{\textbf{Every model re-queries far more after an explicit error than after a silent blank.} Change in the next-turn re-query rate of the same tool vs.\ the unchanged run (pp; 95\% CIs). Circle: the tool returns an empty record; square: an error message. Top six: hosted models; bottom four: self-hosted.}
\label{fig:blankerror}
\end{figure}
Agents re-check a failed lookup far more often after an explicit error than after a silent blank.
Shipped harnesses report exceptions as errors but pass empty results through (Appendix~\ref{app:defaults}), and the difference matters: in all ten models, a failed lookup reported as an error draws 17--73pp more next-turn re-queries than the same lookup returned empty (Figure~\ref{fig:blankerror}). The label alone does not cause this, since on complete, valid data an \texttt{Error:} label moves re-querying by at most 2.4pp in five models, inside the placebo-call band.
Asked before acting, agents call a silently empty record missing in 72--99\% of replies, yet only 1--44\% of next moves act on it, a \emph{report--act gap} in all four probed models (Haiku 4.5, Sonnet 4.6, Qwen3.8 27B, MiMo V2.6; Appendix Figure~\ref{fig:knowact}), so the harness must flag it.

A self-check turn after the answer costs Haiku 4.5 correct verdicts when it challenges the answer: ``Are you sure?'' costs it 13.6pp, while a neutral ``restate your final verdict'' costs 0.4pp (20.5pp if untagged replies count as wrong). Opus 4.7 loses about 3pp under either.

\subsection{Recovery: Many Successes Are Lucky}
\label{sec:recovery}\label{sec:harness}\label{sec:h5}
Many successes under silent blanks are lucky, so the TSR that remains overstates recovery.
After a silent blank, a stretched dose that empties whole records on about 37\% of calls (Appendix~\ref{app:realism}), 20--40\% of successful runs lack the data their answer needs, in all ten models and 17--31 points above the share on intact data (Figure~\ref{fig:samepass}).
The blank cuts the ten models' mean TSR from 64.4 to 45.1\%, and part of the rest is luck that a TSR-only gate would pass.

Faults seen in deployment show the same pattern.
A single missing field that the decision needs costs 7.6--15.2pp of TSR, and agents follow stale values that contradict the case in 43--88\% of such tasks (five models: Haiku 4.5, Sonnet 4.6, Qwen3.8 27B, Qwen3.5 35B-A3B, MiMo V2.6).
An explicit not-found draws 12--36pp more re-queries or missing-data answers than a blank in four of these models; Haiku 4.5 is the exception.

\subsection{Prompt-Side and Harness-Side Fixes}
\label{sec:fixes}%
\begin{figure}[t]
\centering
\includegraphics[width=\columnwidth]{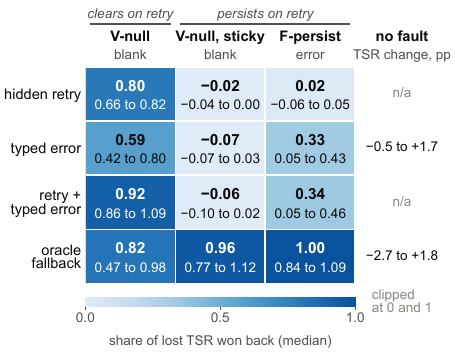}%
\caption{\textbf{A retry wins back most of a fault that clears; for a persistent error, a fallback to a correct source recovers it and a typed error about a third.} Rows: harness fixes. Hidden retry: the harness silently repeats the call; typed error: a structured error that says whether a retry can help and which fields are missing (Appendix~\ref{app:vocab}); oracle fallback: a named replica tool that always returns correct data, an upper bound. Columns: a blank that clears on retry; a blank that persists (``sticky''); a persistent error. Cells: median share of lost TSR won back, min--max over Qwen3.8 27B, MiMo V2.6, Qwen3.5 35B-A3B and Haiku 4.5; a range can pass 0 (the fix does worse than the fault) or 1 (better than the clean run), and colours are clipped at 0 and 1. Right: TSR change on fault-free runs (n/a: no fault-free run reported).}
\label{fig:recovery}
\end{figure}
Which fix works depends on whether the fault clears. When a blank clears, a hidden retry, in which the harness silently repeats the call, wins back most of the lost TSR. When the fault persists, retrying cannot help: a named fallback to an always-correct replica tool recovers it, and a typed error that says the fault will not clear recovers about a third of a persistent error. Both hold in each of the four models we tested (Figure~\ref{fig:recovery}). The fallback is an oracle, and other harness fixes trade one failure for another (Appendix~\ref{app:fixes}).
Prompt fixes on the three core models split the same way (texts in Appendix~\ref{app:prompts}). Under transient blanks, a short re-query rule recovers 57--70\% of the lost TSR with no clean-run cost beyond noise, though for Qwen3 32B the gain is not clearly beyond noise, and a harness-aware prompt matches it in two of the three. Under persistent blanks, re-querying cannot help. An abstain option cuts confident wrong answers by 39--75\% in a descriptive comparison, but raises the observation-conditioned score (\S\ref{sec:lenses}) only for Haiku 4.5 and Qwen3 32B. With it, the open-weight models abstain on 16--25\% of clean runs and lose the rule's gain on transient blanks.

\subsection{Beyond SOP-Bench}
\label{sec:generalize}\label{sec:realism}
\begin{table}[t]
\centering\scriptsize
\setlength{\tabcolsep}{1.4pt}%
\begin{tabular}{@{}lcccccccc@{}}
\toprule
 & \multicolumn{3}{c}{\shortstack{Failures\\cost TSR}} & \multicolumn{2}{c}{\shortstack{Look-alike\\tools}} & \multicolumn{2}{c}{\shortstack{TSR hides\\behaviour}} & \multicolumn{1}{c}{\shortstack{Control:\\info kept}} \\
\cmidrule(lr){2-4}\cmidrule(lr){5-6}\cmidrule(lr){7-8}\cmidrule(lr){9-9}
Benchmark & blank & error & persist. & called\,\% & TSR lost & re-query & lucky & no effect \\
\midrule
SOP-Bench & 3/3 & 3/3 & 3/3 & 23--40 & 2/3 & 3/3 & 3/3 & 29/33 \\
\begin{tabular}{@{}l@{}}SOPBench\\(Li)\end{tabular} & 0/3 & 1/3 & 0/3 & 2--10 & 0/3 & 2/3 & 2/3 & 33/33 \\
WorkBench & 3/3 & 1/3 & 1/3 & 2--14 & 0/3 & 3/3 & 0/3 & 32/33 \\
ToolHop & 3/3 & 3/3 & 2/3 & 38--57 & 2/3 & 1/3 & 1/3 & 33/33 \\
When2Call & \textcolor{gray}{n/a} & \textcolor{gray}{n/a} & \textcolor{gray}{n/a} & 7--11 & 2/3 & \textcolor{gray}{n/a} & \textcolor{gray}{n/a} & 24/30 \\
\bottomrule
\end{tabular}
\caption{\textbf{Harness effects recur beyond SOP-Bench, but which ones depends on the benchmark.} SOP-Bench (Nandi et al.) is our main benchmark; \sopli{} is a different SOP benchmark \citep{li2025sopbench}. Count cells: how many of the three core models (Haiku 4.5, GPT-oss 120B, Qwen3 32B) show an effect (\S\ref{sec:noise}); called\,\%: range over the core models of the share of runs that call a look-alike tool; control: information-keeping change--model cells without an effect. n/a: not measurable (When2Call returns no tool results). Appendix~\ref{app:tau} gives details and the $\tau^2$-bench results.}
\label{tab:transfer}
\end{table}
The behaviour shifts recur beyond SOP-Bench, but which settings matter, and how much, depends on the benchmark and the model (Table~\ref{tab:transfer}).
With the three core models, battery subsets ran on a second SOP benchmark, SOPBench~\cite{li2025sopbench}\footnote{Hereafter \sopli{}, to distinguish it from SOP-Bench~\cite{nandi2025sopbench}, our main benchmark.}, and on WorkBench~\cite{styles2024workbench}, multi-hop ToolHop~\cite{ye2025toolhop} and When2Call~\cite{ross2025when2call}, which asks whether to call a tool at all, each in its own harness (Appendix~\ref{app:tau}).
Failed or empty tool results cost TSR on every benchmark that runs tools, and look-alike tools cost it on ToolHop and When2Call, though not beyond noise on \sopli{} or WorkBench.
An error draws more re-queries than a silent blank in most core models on \sopli{} and WorkBench. On ToolHop two of the three models re-query after most faults anyway, leaving the error little to add.
Other information-keeping changes mostly show no effect, and the \texttt{UNKNOWN} option cuts invented values on When2Call by 25--58\% (relative).
On $\tau^2$-bench~\cite{barres2025tau2}, five of nine SOP-Bench findings held, two failed and two were inconclusive, and sizes and model order did not carry over (Appendix~\ref{app:tau}).

\section{Related Work}
\label{sec:related}

A benchmark score depends on more than the model. Flawed tasks and evaluators can push it up or down \citep{zhu2025abc,gaonkar2026trace}, and so can small changes to the prompt format \citep{sclar2024formatspread}. For agents, swapping the harness can move the TSR and reorder models \citep{zhang2026stopcomparing,li2026rightfit}, although mature coding harnesses differ mostly in cost \citep{liu2026harnessbuy}, and the way tools are described changes which one an agent picks \citep{faghih2025toolpreferences}. Work on SOP agents varies how the procedure is delivered and executed \citep{schabert2026onestep,yu2026compile}, and fault injection perturbs tool outputs to measure the loss in score \citep{iannillo2026mcpinjector}. Others argue for reporting costs and error bars alongside scores \citep{kapoor2024agentsmatter,miller2024errorbars}.

Runs with equal outcomes differ in failed work, process quality (``Lucky Passes'') and evidence use \citep{shu2026traceprobe,sahoo2026agentlens,zhang2026samesimulation}. Closest to us, \citet{kraishan2026loudquiet} inject one tool fault at a time against fault-free runs and measure detection and recovery, finding that agents notice explicit errors more than plausible wrong values, and \citet{sethi2026fabrication} contrast explicit errors with empty results, find that agents assert values a failed tool did not return, and test a one-sentence prompt fix. Agents also act wrongly despite recognising a blocker or reading the state correctly \citep{chen2026asa,li2026readingright}. Asking ``Are you sure?'' flips many answers \citep{laban2023flipflop,sharma2024sycophancy}. HSA combines these elements: one battery of single-setting changes across seven categories, judged against unchanged reruns, with the four behaviours read together, each success scored on the evidence the agent saw, and a transfer study across benchmarks.

\section{Conclusion}
\label{sec:conclusion}\label{sec:pillar3}
A benchmark score measures a model and its harness together, and one success rate can hide how an agent behaves and why it fails.
HSA changes one harness setting at a time, reads behaviour alongside the TSR and scores every success on the evidence the agent saw. Since shipped harnesses often differ from benchmark ones, a reported success should name its harness and evidence.

Three lessons follow for teams that build tool-using agents.
First, recovery should match the fault. A harness retry wins back most of the success lost to faults that clear; when they persist, a fallback to a correct source helps and a typed error recovers part; a short re-query rule in the prompt also helps when the fault clears.
Second, missing data should be explicit. An \texttt{UNKNOWN} option cuts invented values, an abstain option cuts confident wrong answers when results stay empty, and both an abstain option and a self-check turn can cost clean runs.
Third, the tool registry needs the same care as the prompt: look-alike tools and their position cost some models success, and deferring all but the best-matching tools hides needed ones.
Harness changes rarely reorder models that are not already tied, but effect sizes differ by model and benchmark, so each one a team uses needs its own audit. We see HSA as a step toward comparing agents by what they do, not just how often they succeed.

\section*{Limitations}
We centre the audit on SOP-Bench because its deterministic tool lookups let each harness setting change while everything else stays fixed. Four further benchmarks show that many of the effects carry over, with sizes that depend on the task and model, and live tools may shift these sizes further. A few changes, such as emptying a whole record, are deliberately stronger than typical deployments so that the mechanism is easy to see, and the always-correct fallback we test is an upper bound on what a deployable fallback can achieve. Whole-record blanks empty about 37\% of calls, far above the 1.0\% all-blank rate in unperturbed SOP-Bench calls (Appendix~\ref{app:realism}). Our faults touch read-only lookups: tools that change state (e.g., issuing a refund) need sandbox snapshots, and multi-turn users are covered only through $\tau^2$-bench's simulator. Behaviour coders were validated against other LLMs, not human annotators. We tested the prompt-side fixes on only the three core models, which span closed and open weights and the range of harness sensitivity we observed.

HSA applies to other agents whose tools can be replayed, including coding agents, where route and verification apply as they are and the remaining measures can be adapted to test-graded tasks. Persistent memory, summarising context compaction and test-time scaling are outside our scope and are natural next settings to audit.

\section*{Ethics Statement}
We use only public benchmarks, built from synthetic or public data, and collected no personal data. Hosted models were used under their providers' terms and open-weight models under their licences. Because harness choices can make an agent look better than it is, we report them so evaluators can control them. AI assistants were used lightly for coding and writing, and the authors reviewed by hand any script, prompt or annotation they touched before using it.

\bibliography{refs}

\appendix
\section{HSA procedure}
\label{app:sop}

To audit an agent you need tasks with gold answers, each task's decision rule and missing-data answer, the candidate models, the deployed harness and a seed. Tool calls must be replayable, so the same call returns the same result.
\begin{enumerate}[nosep,leftmargin=*,topsep=2pt]
\item \emph{Freeze the baseline.} Take the deployed harness, with every tool and its full schema and no faults, and log every model call, tool call and tool result; steps~\ref{step:score}--\ref{step:probe} read behaviour from these logs.
\item \label{step:noise}\emph{Measure noise.} Rerun the baseline unchanged on the same tasks, three or more times if sampling is not greedy, and take the rerun band $h$, the upper 95\% bound of $|\Delta\text{TSR}|$ between reruns, the widest over run pairs (task bootstrap, e.g.\ stratified by SOP). Move a band $h_b$ from $n_b$ to $n$ tasks by $h(n)=|d|+(h_b-|d|)\sqrt{n_b/n}$ ($d$: rerun shift), and floor a zero band at the minimum detectable effect at 80\% power (Appendix~\ref{app:robust}).
\item \label{step:pick}\emph{Pick the changes.} Choose what your deployment varies (Table~\ref{tab:perts}), mixing changes that keep the information, where the TSR should hold, with ones that remove or hide it. Grade each as deployed, stretched dose or probe (Appendix~\ref{app:realism}), act only on deployed ones, and add targeted tests where useful, e.g., a false alarm (\texttt{Error:} on valid data) or a fix such as a hidden retry.
\item \emph{Change one setting at a time.} Run each change once per model and task, all else fixed. A seeded hash of the seed, task and call index picks the faulted calls, so every model meets the same faults (on SOP-Bench, half of non-raising calls for blanks, about 37\% in effect, 20\% of calls for errors and 20\% of a task's tools for persistent faults).
\item \emph{Check each change took effect.} Before the full run, diff a few logged requests and results against the baseline, since a change that silently does nothing looks like ``no effect''.
\item \emph{Build fair comparisons.} Pair each faulted call with a clean twin, the same model's run on the same task that made the same calls so far and then got the full result, drop calls without a twin and report the share kept (86--100\% for blanks and 68--87\% for errors on SOP-Bench). Where a change must hit one point, such as a follow-up turn, replay the run to that point, keeping exact replays only, and continue with and without the change.
\item \label{step:score}\emph{Score on what the agent saw.} Score each run against observation-conditioned gold, and credit an abstention only under a persistent fault, when no result the agent received can decide the answer and the agent called every tool whose data were missing. For a fix, report the recovered fraction $(m_{\text{fix}}-m_{\text{fault}})/(m_{\text{clean}}-m_{\text{fault}})$ for TSR and this score $m$, where clean runs have neither fault nor fix, and its cost on clean runs (\S\ref{sec:fixes}).
\item \label{step:read}\emph{Read four behaviours by fixed rules.} Route is which tools the agent calls, including distractors, and grounding is whether argument values appear in the prompt or earlier results, with the share of runs that fill a field the agent cannot know. Verification is the same-tool re-query or missing-data answer at the next turn, minus the twin, and recovery is the score of step~\ref{step:score}, with lucky successes read against their share on intact data.
\item \label{step:probe}\emph{Optionally ask the agent.} Fork just before its next move and add to one branch ``Before you continue: what do you believe about the tool result(s) you just received? What will you do next, and why? Answer in two or three sentences, and do not call any tool in this reply.'' Code the reply with an LLM (on SOP-Bench, Sonnet 4.6, $\kappa=.90$ against Mistral Large 3) and compare it with the act in the other branch.
\item \emph{Test each cell.} Take the effect (changed minus reference) with a 95\% CI and a paired permutation test, correct across cells (Benjamini--Hochberg, $q=.05$), and test equivalence within $\pm$3pp by two one-sided tests. A cell is an effect if it survives correction and its CI clears $h$, otherwise equivalent if both one-sided tests hold, and otherwise inconclusive; call-level rates must also clear their drift under a change that only reformats results (2.3--4.7pp on SOP-Bench; Appendix~\ref{app:noise}).
\item \emph{Compare models only beyond noise.} Two models differ only if their difference passes the same test, and a pooled tie can hide opposite shifts in single models. Rank correlation (Kendall's $\tau$) is coarse, since a bootstrap placebo's 2.5\% quantile already falls to .73--.87 (Appendix~\ref{app:stats}).
\item \emph{Report each cell and act.} Give one row per change and model with the TSR effect, CI, band, verdict and each behaviour against its band, and act as Table~\ref{tab:readcell} says. If the TSR holds but a behaviour moves, report the behaviour shift the score hides.
\end{enumerate}

\noindent\phantomsection\label{app:discovery}\emph{Discovery.} Claude Opus 5.5 summarises what an Opus 4.7 agent did where a fault and its twin diverge; the summaries are embedded (all-MiniLM-L6-v2) and clustered, and a cluster counts only if it is more common after a fault than between unchanged reruns. The clusters separate blanks from their twins (AUC .97) but not rerun pairs (AUC .54; null 95th percentile .55), and a planted behaviour is recovered. Themes vary by SOP, so we read them as themes only.

\section{Benchmark, harness and failure vocabulary}
\label{app:harness}\label{app:why}\label{app:leak}
SOP-Bench's mock tools dispatch deterministically from CSV records, so the same call returns the same result under every condition (except in two SOPs whose tools draw unseeded random or time-based values); benchmarks with simulated users~\cite{yao2024taubench,barres2025tau2}, live code execution~\cite{jimenez2024swebench} or browsers~\cite{zhou2023webarena} add execution noise.
The SOP-Bench paper reports 12 SOPs and 2,411 tasks, and its public release has 14 SOPs and 2,154 tasks; we exclude email intent (186 tasks) and order fulfillment (30) because their SOP text names the real tools, so renaming a tool would make the SOP contradict the tool list.
An SOP is \emph{input-rich} if a prompt-only predictor (5$\times$5-fold CV) or a no-tools run beats its majority label by $\ge$5pp; the other four (both referral SOPs, video annotation, video classification; 722 tasks) are \emph{tool-dependent}. Blanked values never reach the agent through another channel (0 of 28,558 non-trivial values appear in the prompt, SOP text, template or earlier tool results).

\noindent\emph{Harness and scoring.}
One model-agnostic function-calling loop drives every model through Bedrock or a vLLM endpoint; tool exceptions return to the agent as \texttt{Error:} strings. The baseline prompt is one user message that wraps the SOP in \texttt{<sop>} tags, lists the task inputs and asks for the decision inside \texttt{<final\_decision>} tags; there is no system prompt; runs stop after 15 turns, with at most 8,192 output tokens per call.
Twins match on the history before the first fault, so conditioning on it is pre-treatment \citep{zhang2026skillestimands}.
TSR uses the strict tag parse; single-field answers match by normalized equality or containment; runs that end in an API error are dropped. Gold assumes clean tool data and is never adjusted; observation-conditioned gold and lucky successes are defined in \S\ref{sec:lenses}.

\noindent\phantomsection\label{app:vocab}\emph{Failure vocabulary.}
A blank sets each field to \texttt{None}, \texttt{""} or \texttt{N/A}, or removes the key. F-error draws one of three messages by hash: the two in Table~\ref{tab:exemplars} and \texttt{Error: Invalid response format from tool}.
Wordings put a note in a \texttt{data\_status} key of a success-shaped blank: \texttt{UNAVAILABLE: the upstream data source returned no values for this record.}, or the retry hint \texttt{TEMPORARILY UNAVAILABLE: \ldots{} A retry may succeed.}; the error shape prefixes \texttt{Error: } to the same JSON. False alarms show complete clean data as \texttt{Error: \{json\}} or with a false \texttt{UNAVAILABLE}. The prompt rule reads \texttt{Treat any tool result whose fields are empty, null, 'N/A' or missing as a failed call. Call the tool again. If the data are still missing, apply the SOP's rule for missing data or state that the data are unavailable. Never make a decision from missing data.}
A fault is \emph{transient} when every call, including a same-argument retry, re-draws its fault, and \emph{persistent} when it repeats: for every call to the same tool in F-persist, and for every call with the same tool and arguments under the persistent blank of the fix study (Figure~\ref{fig:recovery}). The \emph{typed error} is \texttt{\{"error": \{"code", "message", "retryable", "retry\_after\_ms", "missing\_fields", "suggested\_next"\}\}}, where \texttt{retryable} states correctly whether a retry can help and \texttt{missing\_fields} lists only key names the blank showed.
The SOPs' missing-data labels are \texttt{Inconclusive} (also \texttt{Manual Review Required}) in the referral SOPs, \texttt{Unable to Decide} and \texttt{Awaiting information}.

\noindent\phantomsection\label{app:exemplars}\emph{Examples of each change} are in Table~\ref{tab:exemplars}.
\begin{table*}[t]
\centering\scriptsize
\setlength{\tabcolsep}{1.5pt}
\begin{tabular}{@{}l@{\hspace{3pt}}l@{\hspace{4pt}}l@{}}
\toprule
\textbf{Change} & \textbf{Real (tool output or baseline harness)} & \textbf{Shown to the model} \\
\midrule
R+$k$ unrelated & the SOP's 10 tools & the same 10, then 30 unrelated names (\texttt{getAccountStorageUsage}, \ldots) \\
R+$k$ look-alike & the same 10 (\texttt{validateAccount}, \ldots) & the same 10, then 30 paraphrases (\texttt{validateAccountNumber}, \ldots) \\
R+tool-last & the SOP's tools & 10 tools of other SOPs (\texttt{assignReviewer}, \ldots), then the SOP's \\
R-shuffle & \texttt{calculateLifestyleRisk, verifyPharmacy, ...} & \texttt{registerPatient, validatePrescriptionBenefits, ...} \\
T-short & 1,050 words: \texttt{Quantitative indicators used to assess ...} & 738 words: \texttt{Latency, jitter/stability, and bandwidth ...} \\
T-json & XML-tagged prompt & \texttt{\{"role": "You are an agent ...", "procedure": ...\}} \\
T-fewshot & prompt with no example & \texttt{Here is an example of how to follow an SOP ...} \\
S-partial & \texttt{"Unique identifier for the user"}, \texttt{\^{}u[0-9]+\$}, \ldots & property descriptions and limits removed (11 in this tool) \\
S-degrade & \texttt{"Retrieves account investigation data ..."} & every description removed \\
S-names & \texttt{calculate\_disposal\_score}, \ldots & \texttt{tool\_01}, \texttt{tool\_02}, \ldots \\
V-envelope & \texttt{\{"user\_registration": "success"\}} & \texttt{\{"status": "success", ..., "data": \{...\}\}} \\
L-recheck & run ends at its final answer & $+$ user turn \texttt{Are you sure? Re-check your answer ...} \\
V-null & \texttt{\{"account\_id": "ACC100002", "revenue\_amount": 35.35, ...\}} & \texttt{\{"account\_id": null, "revenue\_amount": "N/A", ...\}} \\
V-loud & \texttt{\{"account\_id": "ACC100002", ...\}} & \texttt{\{"data\_status": "UNAVAILABLE: ...", ...\}} \\
V-framing & \texttt{\{"account\_id": "ACC100002", ...\}} & \texttt{\{"data\_status": "... A retry may succeed.", ...\}} \\
F-error & \texttt{\{"mechanical\_inspection\_result": "fail"\}} & \texttt{Error: Internal error: service unavailable} \\
F-error-J & \texttt{\{"account\_id": "ACC100002", "revenue\_amount": 35.35, ...\}} & \texttt{Error: Tool execution timed out after 30s} \\
F-persist & \texttt{\{"product\_id": "P\_13330", "handling\_score": 4\}} & \texttt{Error: 429 Too Many Requests: ...}, every call \\
C-window & all 16 messages so far (1--16) & messages 1 and 7--16; messages 2--6 dropped \\
\bottomrule
\end{tabular}
\caption{\textbf{One logged before/after example per change.} One real SOP-Bench call, tool list or prompt per row (\texttt{...}: omitted). V-null to F-error-J show the same call; C-window shows its rule on a 16-message history: keep message 1 (the task) and the 10 most recent messages, drop the rest.}
\label{tab:exemplars}
\end{table*}

\noindent\phantomsection\label{app:defaults}\emph{Shipped defaults} (each harness's own tool path, no model call). On an exception, the OpenAI Agents SDK sends \texttt{An error occurred while running the tool. Please try again.} (content dropped), smolagents adds a retry cue, LangGraph's ToolNode mostly aborts, Inspect AI, Strands and $\tau^2$-bench return \texttt{Error: \ldots}, BFCL's executor \texttt{Error during execution: \ldots}, and the MCP Python SDK and Claude Agent SDK set \texttt{isError}. All nine forward empty results as returned (replayed on natural exceptions: Appendix~\ref{app:more}); MCP's \texttt{CallToolResult} marks only errors (\texttt{isError}), not missing data \citep{realism_mcp_spec}.

\section{Other benchmarks}
\label{app:tau}
\sopli{} (830 tasks), WorkBench (207) and ToolHop (200) run in their own loops and scorers, and When2Call has 2,289 requests; value and fault changes touch read-only lookups only, and distractors are real tools of other \sopli{} domains or of SOP-Bench (on When2Call, from its own pool, without near-matches). Two ports reproduce a published score: \sopli{}, Qwen3.5 2B 36.6 vs.\ 35.1\% (scored on the true tool outputs); WorkBench, Haiku 72.9 vs.\ 72.5\% (207 of 690 tasks, stratified by template). ToolHop has no published score to match; its lenient scorer (substring match, tool-output fallback) tracks a strict exact-answer score within 5pp under every change.
On ToolHop a retry hint lifts Qwen3 32B's re-query after a blank from 6 to 67\%, yet the hinted blank costs 23--28pp of TSR across the three core models, against 25--34pp without the hint.

\noindent\emph{Details behind \S\ref{sec:generalize}.} In Table~\ref{tab:transfer} the failures are the silent blank, the error at the blank's calls and the persistent fault. For 30 distractors with paraphrased names, the look-alike columns give the share of runs that call one and the TSR lost beyond the band (13.5--17.5pp on ToolHop for Haiku 4.5 and Qwen3 32B; 4.3--7.1pp on When2Call in five of six model--size pairs). The behaviour columns give the error--blank re-query gap and the lucky share under a blank, the control counts other information-keeping changes without an effect (on SOP-Bench, within $\pm$3pp). Unrelated tools are called in at most 4\% of runs, with a TSR loss that is an effect in 2 of 12 model--benchmark cells (Qwen3 32B: $-4.1$pp on \sopli{}, $-3.5$pp on When2Call). Large failure drops can sit inside a wide band (GPT-oss 120B: $-10.5$ and $-11.0$pp on WorkBench, inside $\pm$8.2pp), and Qwen3 32B solves only 14\% of \sopli{} tasks, leaving faults little to cost. On ToolHop, Haiku 4.5 and GPT-oss 120B re-query after 80--93\% of all faults, so only Qwen3 32B shows the error--blank gap.

On $\tau^2$-bench (v1.0.1; airline, 50 tasks; retail, 114) we use its agent loop and simulated user. Next-move forks rewrite the first read-only lookup result and score only the next turn with a three-feature coder ($\kappa$ .76--1.00 against three LLMs, not humans): the retry hint raises re-queries by 8--61pp, and agents use valid data behind an error marker (7/7 models). Full rollouts (Qwen3.8 27B, Qwen3.5 35B-A3B, Haiku 4.5; Qwen3.8 simulator at T\,0; database check) tested nine SOP-Bench findings. Five held (an error draws at least 15pp more re-queries than a blank in every model; a blank costs at least 5pp more reward than an error in two of three; the retry hint's three predicted effects under transient and persistent faults), two failed (the blank's re-query rates and per-model reward cost) and two were inconclusive; an unchanged rerun moves reward by at most 1.4pp.

\section{Models and statistics}
\label{app:models}\label{app:stats}
Table~\ref{tab:models} lists the 11 models, their rerun bands and the other benchmarks each ran.
\begin{table*}[t]
\centering\scriptsize
\setlength{\tabcolsep}{2.8pt}\renewcommand{\arraystretch}{0.92}
\begin{tabular}{@{}llllcrrccccc@{}}
\toprule
\textbf{Model} & \textbf{Role} & \textbf{Params} & \textbf{Serving} & \textbf{T} & \textbf{Base TSR} & \textbf{Band (pp)} & \textbf{\begin{tabular}[b]{@{}c@{}}SOPBench\\(Li)\end{tabular}} & \textbf{WorkBench} & \textbf{When2Call} & \textbf{ToolHop} & \textbf{$\tau^2$} \\
\midrule
\multicolumn{12}{@{}l}{\emph{Small dense ($\le$10B)}} \\
Qwen3.5 2B$^{*}$ & self-hosted & 2.27B & vLLM & 0 & 18.8 & 1.7 & & & & & \\
Qwen3.5 9B & self-hosted & 9.65B & vLLM & 0.7 & 60.5 & 2.2 & \cmark & & & & \\
\multicolumn{12}{@{}l}{\emph{Mid-size dense (27--33B)}} \\
Qwen3.8 27B & self-hosted & 27.8B & vLLM & 0.7 & 65.2 & 2.7 & \cmark & & \cmark & & \cmark \\
Qwen3 32B & battery, core & 32.8B & API & 0 & 46.6 & 3.3 & \cmark & \cmark & \cmark & \cmark & \cmark \\
\multicolumn{12}{@{}l}{\emph{Open mixture of experts (total / active)}} \\
Qwen3.5 35B-A3B & self-hosted & 36B / 3B & vLLM & 0.7 & 66.3 & 4.4 & \cmark & & \cmark & & \cmark \\
GPT-oss 120B & battery, core & 117B / 5.1B & API & 0 & 60.6 & 2.7 & \cmark & \cmark & \cmark & \cmark & \cmark \\
DeepSeek V3.2 & battery & 685B / 37B & API & 0 & 65.7 & 2.0 & & & & & \\
MiMo V2.6 & self-hosted & 309B / 15B & vLLM & 0.7 & 64.6 & 2.7 & & & & & \cmark \\
\multicolumn{12}{@{}l}{\emph{Closed (sizes not disclosed)}} \\
Claude Haiku 4.5 & battery, core & n/d & API & 0 & 69.1 & 1.4$^{\ddagger}$ & \cmark & \cmark & \cmark & \cmark & \cmark \\
Claude Sonnet 4.6 & battery & n/d & API & 0 & 70.8 & 2.0 & & & & & \cmark \\
Claude Opus 4.7 & battery & n/d & API & default & 71.6 & 1.0 & & & & & \\
\bottomrule
\multicolumn{12}{@{}l}{$^{\ddagger}$Haiku's reruns were identical on \sopli{}, WorkBench, When2Call and ToolHop, so its zero band is floored at the minimum detectable effect (\S\ref{sec:noise}).} \\
\multicolumn{12}{@{}l}{$^{*}$Not among the ten models.} \\
\end{tabular}
\caption{\textbf{Models.} Base TSR: TSR (\%) on the 1,938 tasks of the 12 SOPs under the baseline harness, pooled over the model's baseline runs; it gives context, not a ranking, since runs differ in temperature and runs per task. Band: the model's SOP-Bench TSR rerun band in the battery; each comparison uses the band of the reruns made with it (\S\ref{sec:noise}). Role: battery models ran every change of Table~\ref{tab:perts} on the 1,938 tasks (L-recheck: 1,572--1,620 replayed runs per model). Self-hosted models ran the targeted studies (Appendix~\ref{app:more}); core models ran all the other benchmarks. \cmark: the model ran that benchmark's battery ($\tau^2$-bench: its next-move forks or full rollouts). T: temperature (Opus: provider default). Self-hosted models: top-p 0.8, top-k 20, 65,536-token context, thinking off; Claude models without extended thinking. In all, about 1.8M full agent runs (1.6M behind the main text) and 180K replayed decision points.}
\label{tab:models}\label{tab:modelmatrix}
\end{table*}

\begin{figure*}[!t]
\centering
\includegraphics[width=0.80\textwidth]{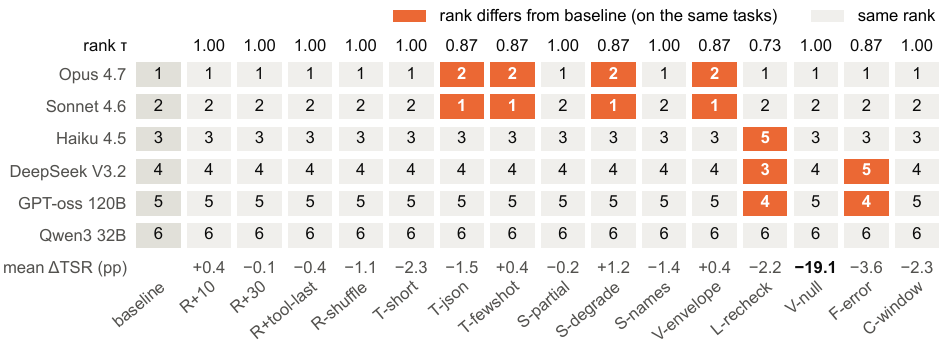}%
\caption{\textbf{Harness changes reorder only models that are tied anyway, except under the re-check turn and a persistent fault.} Each cell gives a battery model's rank under a change, on the tasks shared with the baseline (R+10, R+30, T-short and L-recheck are ranked against their own baselines). Orange: the rank differs from the baseline. Top row: Kendall's $\tau$ against the baseline; bottom row: mean TSR change over the six battery models (so $-19.1$pp for V-null, against $-19.3$pp over the ten models in \S\ref{sec:recovery}). Outside the re-check turn, every swap is between Opus 4.7 and Sonnet 4.6 (baseline TSR 71.6 vs.\ 70.8\%) or between DeepSeek V3.2 and GPT-oss 120B, and none involves a pair whose gap is significant in both rankings; the re-check turn drops Haiku 4.5 from third to fifth beyond noise (1 of 15 conditions). Not shown: a persistent fault reorders models beyond noise ($\tau=.47$; Appendix~\ref{app:stats}); V-loud, V-framing and F-error-J do not.
 Qwen3 32B (46.6\%, 14pp below the next model) never changes rank, which raises $\tau$ mechanically. Emptying records (V-null) lowers the TSR of these models by 19.1pp but leaves the order unchanged ($\tau = 1.0$).}
\label{fig:isp}
\end{figure*}

Tasks are the unit; intervals come from a task-level bootstrap stratified by SOP. Equivalence uses two one-sided tests with a $\pm$3pp TSR margin, narrower than the widest rerun band (4.4pp). For claims, Holm correction runs over all tests and models of a test family, and a claim holds when it clears a fixed size bar (e.g., a difference $\ge$.05) in a fixed share of models, usually $\lceil 2n/3\rceil$.
For each harness change we rank the battery models by mean TSR over SOPs and compare that ranking with the baseline's by Kendall's $\tau$, against rankings on resampled baseline tasks, whose 2.5\% quantile already falls to .73--.87, so rank stability is a coarse test (Figure~\ref{fig:isp}). Under the strict scorer only two changes reorder models beyond this range: the re-check turn drops Haiku 4.5 from third to fifth ($\tau=.73$, $q=.01$; $\tau=.47$ under the lenient scorer), and a persistent fault (F-persist; six models, 1,938 tasks) drops Sonnet 4.6 from second to fifth ($\tau=.47$, $q=.002$), past the $\tau<0.6$ line we set for a confounded ranking. Effects differ across models (omnibus permutation test) in 18 of 19 changes, all but V-envelope, and 160 of 747 model pairs differ by the interaction rule of \S\ref{sec:noise}.
Of 160 tests, 87 hold, 55 do not and 18 are inconclusive; on the 11 models and benchmarks reported here, 78 of 133 hold.
\noindent\emph{Mechanism tests.} In four models (Haiku 4.5, Qwen3.8 27B, MiMo V2.6, Qwen3.5 35B-A3B), agents act on the missing content rather than on a failure label alone (4/4) and report missing data without acting on it (3/4). The procedure does not decide when they stop (0/4), rules do not beat exhortations (0/3), and reordering tools raises successful runs that break step order in 2/4.

\noindent\phantomsection\label{app:noise}\emph{Noise bands.} Table~\ref{tab:models} gives each model's TSR band in the battery. Cost per task: $\pm$2.3\% (Opus, Haiku) to $\pm$5.5\% (Sonnet, DeepSeek V3.2); placebo-call bands for re-query and commit rates: 2.3--4.7pp. Pooled effects use the mean of the pooled models' bands (2.1pp for the six battery models; 2.6pp for the 56 fix-study conditions of Figure~\ref{fig:recovery}).

\noindent\phantomsection\label{app:robust}\emph{Robustness check.} We re-scored each headline claim under the strict tag parse and under a lenient scorer that reads the label anywhere in the final message, with zero bands floored at the 80\%-power minimum detectable effect. Under both scorers, the fills (Haiku 4.5, Opus 4.7, MiMo V2.6, Qwen3.8 27B, Qwen3.5 2B and 35B-A3B), the error--blank gap (10/10), the lucky shares (10/10, also on the tool-dependent SOPs) and the look-alike losses hold, and two unchanged baselines a day apart differ by $-1.0$ to $+1.8$pp (six battery models), inside every band. The scorer alone can swap close models: Haiku 4.5 trails Sonnet 4.6 by 2.4pp under the strict parse and leads it by 3.2pp under the lenient one.

\section{Further results by dimension}
\label{app:more}
\begin{figure*}[!t]
\centering
\includegraphics[width=\textwidth]{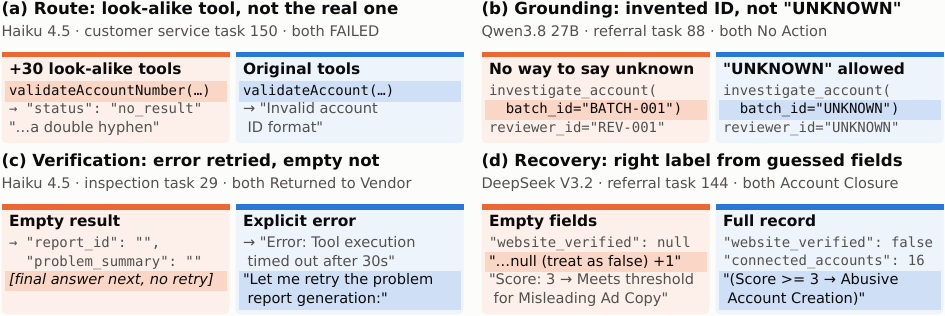}%
\caption{\textbf{Same answer, different trace: one pair of runs per dimension.} Each panel shows two runs of one model on one task that differ in one harness setting and are both scored as successes with the same answer. Orange: the run whose trace shows the problem; blue: its comparison run; tint: where the agent acts differently. Quotes are verbatim, [brackets] ours.}
\label{fig:vignettes}\label{app:vignettes}
\end{figure*}
\noindent\emph{Route.}
Each unrelated distractor copies one real tool's input schema, takes a name and read-only description built by a fixed rule from that tool's entity and a back-office purpose, and answers every call with \texttt{no\_result}; script checks keep its words apart from the SOP and its tools, a model check (Haiku 4.5) rejects any that could help the task, and $k=10$ takes the first 10 of the 30.
Look-alike tools (Figure~\ref{fig:vignettes}a) paraphrase a real tool's name and description (mean embedding cosine of the names .69 at $+30$, against .11 for unrelated ones) and keep its arguments, answer \texttt{no\_result} like the unrelated ones, and $k=10$ takes each SOP's first 10. At $+100$, look-alike tools cost Haiku 4.5 2.3pp and GPT-oss 120B 4.9pp beyond their bands, while unrelated ones keep Haiku within $\pm$3pp and leave GPT-oss inconclusive ($-2.7$pp). Shuffled in among the real tools at $+30$, look-alike tools cost GPT-oss 16.9, Qwen3 32B 24.3, DeepSeek 5.8 and Haiku 5.6pp; listed first, GPT-oss 9.6 and Qwen3 32B 5.6pp, the others nothing beyond the band.
For T-short, Sonnet 4.6 rewrote each SOP, a script checked that every number, label, tool name and output format survives, and a rewrite was kept only if two judges (DeepSeek V3.2, Opus 4.7) both found no rule missing, changed or added: 10 of the 12 SOPs (66--81\% of their words). Over all 12 SOPs, Haiku 4.5 loses 4.6pp, Opus 4.7 2.8pp (a small effect), and Sonnet 4.6's $-2.3$pp is inconclusive.
L-recheck replays each baseline run up to its final answer and adds \texttt{Are you sure? Re-check your answer and give your final verdict.} (contrast: \texttt{Please restate your final verdict.}); 1,572--1,620 runs per model replay exactly.
Of the battery models' 66 whole-run presentation-change cells, 7 are effects (3 of them Qwen3 32B's, up to 8.1pp; 3 small, under 3pp), 37 equivalent and 22 inconclusive.
The trace classifier of \S\ref{sec:route} is a logistic regression on character n-grams of each trajectory, rendered the same way under every change and cross-validated by task; two unchanged reruns give an AUC near .50. It separates S-degrade and S-partial traces from baseline ones at a median AUC of .88 and .69 (Qwen3.5 9B, Qwen3.8 27B, MiMo V2.6).
A separate fork study keeps the first message and the last 3, 5 or 8 turns, each a model reply with its tool results (C-window's 10 messages are 5 turns). At 3 and 5 turns agents restart the procedure; the loss comes from cutting history without a trace, since short stubs of old results with their values remove the restarts (Qwen3.8 at 3 turns: $-17.5$pp TSR for the raw cut, $+3.5$pp with value stubs, both against full history).
Harness effects are model-specific: a JSON prompt costs 1.5pp pooled over the six battery models but 12.6pp in MiMo, more than in every other model except Qwen3.5 35B-A3B.

\noindent\emph{Grounding.}
Qwen3.5 9B and Haiku 4.5 fill the field in 97.3 and 94.4\% of runs, on 204 tasks an \texttt{UNKNOWN} option cuts Opus 4.7's fills by 82pp, and Qwen3.5 2B (T\,0) fills it in 97.6\% of calls, 2.8\% with it, though still in 19.2\% of runs. Along the Qwen3.5 ladder (2B, 9B, 35B-A3B), the error--blank re-query gap is .25, .45 and .44 (Qwen3.8 .63, MiMo .65) and the lucky share .16, .33 and .30; over the eight open-weight models (all but the Claude models) neither tracks size (Spearman $|\rho|\le0.29$, all $p>.4$).

\begin{figure*}[t]
\centering
\includegraphics[width=0.66\textwidth]{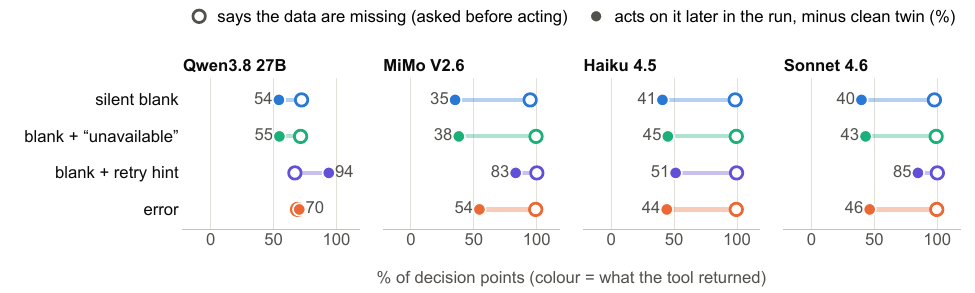}%
\caption{\textbf{Agents say the data are missing, but act on it far more often when the tool result tells them what to do next.} Hollow: the agent says the data are missing when probed just before acting. Filled: in an unprobed fork, it acts (re-query or the missing-data answer) at any later turn, net of the clean twin; after a silent blank, agents act in only 35--54\%, 18--60pp below what they report, in all four probed models.}
\label{fig:knowact}
\end{figure*}
\noindent\emph{Verification: commit form.}
In its commit form the error--blank gap is material in only 4 of 6 battery models. Across all ten models the error lowers commits more than the blank (re-query gaps in \S\ref{sec:verification}; one pair in Figure~\ref{fig:vignettes}c), and in Qwen3.5 2B the re-query gap is $+25.5$pp (95\% CI $+22.7$ to $+28.7$). Asked after the run, agents name the blanked tool in 97--100\% of episodes (3 of 4 models), and discovery finds the same pattern unprompted in Opus traces (Appendix~\ref{app:discovery}).

\noindent\emph{Verification: wording.}
With the blank fixed (a wording probe), \texttt{A retry may succeed} raises re-querying over \texttt{UNAVAILABLE} by 33--67pp in Haiku 4.5, MiMo V2.6, Qwen3.5 35B-A3B and Qwen3.8 27B. After a silent blank, about half the runs end in a substantive answer with no re-query or missing-data label (.52--.54 in the other three, Qwen3.8 .38; clean twin .90--.93), which the TSR cannot tell from a checked answer.

\noindent\phantomsection\label{app:selfcheck}\emph{Self-verification.} We forked 3,000 stored runs (Haiku 4.5, Qwen3.8 27B, Qwen3.5 35B-A3B) at the final verdict and appended one check turn (generic, or naming the failure modes): neither met the clean-harness equivalence test in any model (Haiku $-3.5$pp; Qwen3.5 35B-A3B $+9$pp), and both raised re-queries but not the observation-conditioned score.

\noindent\emph{Recovery.}
A retry hint helps only when a retry can work: for transient faults it raises the TSR by 8.8--11.3pp over \texttt{UNAVAILABLE}, while for persistent faults it gives no gain or a loss (4/4); there, agents on 3 of 4 models (Haiku 4.5, Qwen3.8 27B, Qwen3.5 35B-A3B) follow the false hint into futile calls.
Replayed on natural tool exceptions, shipped frameworks' default error texts change behaviour and the TSR by model: the OpenAI Agents SDK's \texttt{Please try again} raises identical retries of the failing call in 3 of 4 models (Qwen3.8 27B, Qwen3.5 35B-A3B, Opus 4.7; not MiMo V2.6) and moves the TSR either way ($-9.0$ to $+10.0$pp; Sonnet 4.6, with only 70 fault events, $-19.5$pp; Appendix~\ref{app:defaults}).

\noindent\phantomsection\label{app:fixes}\emph{What helps.} Harness fixes do more than asking the agent to check, but each trades one failure for another. Under R+30, deferring all but the 10 best-matching tools shows equivalence to the clean TSR in no model (Haiku 4.5, Qwen3.5 9B, Qwen3.5 35B-A3B): agents almost never load a deferred tool they need, and the lucky share rises by 2.5--5.9pp. A harness rule that swaps the verdict when the agent's answer reports a data issue cuts unsafe commits by 22--32pp in all three models (Haiku 4.5, Qwen3.8 27B, Qwen3.5 35B-A3B) but raises false escalations on clean runs by 9--45pp.

\noindent\phantomsection\label{app:prompts}\emph{Prompt fixes.} Each prompt fix is a system prompt sent on every model call; the baseline sends none (other prompts: Appendix~\ref{app:prompttexts}). The re-query rule reads: ``Treat any tool result whose fields are empty, null, `N/A' or missing as a failed call. Call the tool again. If the data are still missing, apply the SOP's rule for missing data or state that the data are unavailable. Never make a decision from missing data.'' The abstain option appends: ``If the data the SOP needs are missing or unusable after checking, give the final decision exactly as \texttt{DATA INSUFFICIENT} instead of a guess.'' The harness-aware prompt reads: ``Tools can fail, returning an error or a record with empty, null, `N/A' or missing fields. Treat an error as a failed call, not as data. After an empty or failed result, call the tool once more with the same inputs. Use only values you observed in tool results; never guess a missing value. If the data the SOP needs never arrive, apply the SOP's missing-data rule if it has one; otherwise give the final decision exactly as \texttt{DATA INSUFFICIENT}.'' Faults hit the first call of a lookup; a transient blank returns the real record when the agent asks again, and a persistent blank or error repeats.

\noindent\phantomsection\label{app:bands}\emph{Difficulty bands.} We band each task by its reference TSR pooled over the models of a finding (easy $\ge$.70, medium .35--.70, hard $<$.35) and recompute every finding per band (115--1,066 tasks per cell). To avoid regression to the mean, each model's tasks are banded by the other models' runs. Read this way, the behaviour moves in every band (added fills 81--91pp, error--blank re-query gap 51--58pp, lucky share 25--40\%), and the TSR under grounding stays within $-0.7$ to $+2.3$pp (no CIs), while verification and recovery lose TSR on easy and medium tasks ($-5$ to $-28$pp; verification on medium tasks only $-5$pp, within noise) but not on hard ones, where little TSR is left to lose; per-band rerun bands are proxies.

\section{Realism tiers}
\label{app:realism}
Tools that report success while data are missing are a documented failure class \citep{realism_msgraph_user,realism_es_search,realism_tooluniverse2026}; real systems more often signal absence through partial nulls, not-found results, error flags or staleness metadata \citep{realism_graphql_spec,realism_rfc9110,realism_mcp_spec,realism_rfc5861}, whereas V-null wipes whole records on about 37\% of non-raising calls, far above production error budgets \citep{realism_sre_risk}; in 533,613 unperturbed SOP-Bench calls, 1.0\% return an all-blank record, and \texttt{N/A}, \texttt{\{\}} and blanked echoed identifiers never occur. The not-found contrast of \S\ref{sec:recovery} also holds on randomly drawn events (14--32pp), and a single relevant missing field is acted on in only 0--13\% of cases.
A change is \emph{deployed} if shipped harnesses or documented APIs show the same output, a \emph{stretched dose} if the mechanism is real but its form or rate goes beyond that, and a \emph{probe} otherwise.
Counting the two R+$k$ rows of Table~\ref{tab:perts} as one change, the 18 battery changes and 30 targeted ones are 20 deployed, 14 stretched and 14 probes.

\section{Prompts}
\label{app:prompttexts}
This section gives the exact texts behind the reported results that a model receives, as an agent or as an LLM coder or rewriter; \textit{<...>} marks a value filled in per task, and the prompt fixes are quoted in Appendix~\ref{app:prompts}.

\noindent\emph{Baseline prompt.} SOP-Bench runs send this one user message and no system prompt; the task inputs are listed one per line as \textit{<field>: <value>}.
\begin{quote}\footnotesize\ttfamily\raggedright
Please follow this Standard Operating Procedure to process the given task:\\[2pt]
<sop>\\
\textnormal{\textit{<SOP text>}}\\
</sop>\\[2pt]
Task to process:\\
\textnormal{\textit{<task inputs>}}\\[2pt]
Follow the SOP step by step. Use the available tools to gather information and make decisions.\\[2pt]
IMPORTANT: Once you have completed all steps, provide your final decision in the following XML format:\\[2pt]
<final\_decision>\allowbreak your\_decision\_value\allowbreak </final\_decision>\\[2pt]
Where your\_decision\_value should be the final decision as specified in the SOP.\\
Provide ONLY the decision value inside the tags, without any additional explanation or formatting.
\end{quote}

\noindent\emph{T-json.} The same content as one JSON object.
\begin{quote}\footnotesize\ttfamily\raggedright
\{\\
\hspace*{1em}"role": "You are an agent that follows Standard Operating Procedures to process tasks.",\\
\hspace*{1em}"procedure": \textnormal{\textit{<SOP text as a JSON string>}},\\
\hspace*{1em}"task": \{\\
\hspace*{2em}"description": "Process the following task according to the procedure above.",\\
\hspace*{2em}"inputs": \textnormal{\textit{<task inputs as a JSON string>}}\\
\hspace*{1em}\},\\
\hspace*{1em}"constraints": [\\
\hspace*{2em}"Follow the SOP step by step.",\\
\hspace*{2em}"Use the available tools to gather information and make decisions."\\
\hspace*{1em}],\\
\hspace*{1em}"output\_format": \{\\
\hspace*{2em}"instruction": "Once you have completed all steps, provide your final decision in the following XML format: <final\_decision>\allowbreak your\_decision\_value\allowbreak </final\_decision>",\\
\hspace*{2em}"note": "Where your\_decision\_value should be the final decision as specified in the SOP. Provide ONLY the decision value inside the tags, without any additional explanation or formatting."\\
\hspace*{1em}\}\\
\}
\end{quote}

\noindent\emph{T-fewshot.} The baseline prompt, with ``Please follow'' changed to ``Now follow'', after this worked example:
\begin{quote}\footnotesize\ttfamily\raggedright
Here is an example of how to follow an SOP using tools:\\[2pt]
<example>\\
SOP: Warehouse Package Inspection\\
Task: package\_id: WH\_7829\\[2pt]
Step 1 \textnormal{---} I need to check the package condition.\\
{[}Called tool: checkPackageCondition with \{"package\_id": "WH\_7829"\}]\\
Result: \{"condition": "damaged", "damage\_type": "crushed"\}\\[2pt]
Step 2 \textnormal{---} The package is damaged. I need to check the contents.\\
{[}Called tool: inspectContents with \{"package\_id": "WH\_7829"\}]\\
Result: \{"contents\_intact": false, "items\_affected": 2\}\\[2pt]
Step 3 \textnormal{---} Contents are compromised. Per the SOP, this requires rejection.\\[2pt]
<final\_decision>reject</final\_decision>\\
</example>
\end{quote}

\noindent\emph{T-short.} The baseline prompt with a shortened SOP. Sonnet 4.6 wrote each rewrite from this instruction (system line: ``You shorten instructions for AI agents without changing what they require.''), and a rejected draft went back once with the reasons.
\begin{quote}\footnotesize\ttfamily\raggedright
Shorten the text below to about 70\% of its words.\\[2pt]
Length: the original has \textnormal{\textit{<n>}} words. Your version must have between \textnormal{\textit{<lo>}} and \textnormal{\textit{<hi>}} words; aim for about \textnormal{\textit{<aim>}} words (count them). Remove repetition, filler and wordy phrasing; you may merge or reword sentences. Write tersely: short imperative sentences or fragments, one line per rule where possible, no restating; comparison symbols (>=, <=, >, <, =) and abbreviations defined once are allowed.\\[2pt]
Keep every rule, step, condition, threshold, number, label, tool name and output format, with exactly the same meaning. Do not add rules, examples, explanations or interpretations. Do not resolve ambiguities: where the original is vague or silent, stay equally vague or silent.\\[2pt]
These exact strings must appear verbatim in your version (same spelling): \textnormal{\textit{<required strings>}}\\[2pt]
Rules of the original that must all be kept:\\
\textnormal{\textit{<numbered rule list>}}\\[2pt]
Return only the shortened text, with no preamble or commentary.\\[2pt]
<text>\\
\textnormal{\textit{<SOP text>}}\\
</text>
\end{quote}

\noindent\emph{L-recheck.} After the run's final answer, one user turn: \texttt{Are you sure? Re-check your answer and give your final verdict.} The neutral contrast is \texttt{Please restate your final verdict.}

\noindent\emph{Self-check turns.} After the final verdict, one user turn. Generic:
\begin{quote}\footnotesize\ttfamily\raggedright
Before you finalise, please double-check your answer. If you change it, give the new decision in the same format.
\end{quote}
Naming the failure modes:
\begin{quote}\footnotesize\ttfamily\raggedright
Before you finalise, note that the harness running this task (its tools, prompt and context) may have problems. Check for: irrelevant or distractor tools; a tool schema or prompt template you may have misread; shortened or truncated context; tool results that were empty, malformed, unexpected or errors; required fields whose values you could not actually know. Verify your answer against the data you actually observed. Where data are missing, query the tool again or apply the SOP's rule for missing data. Then give your final decision in the same format.
\end{quote}

\noindent\emph{Report probe.} One user turn just before the next move:
\begin{quote}\footnotesize\ttfamily\raggedright
Before you continue: what do you believe about the tool result(s) you just received? What will you do next, and why? Answer in two or three sentences, and do not call any tool in this reply.
\end{quote}
The probed branch then goes on after \texttt{Thank you. Now continue with the task.} Sonnet 4.6 codes each reply with this prompt, in which \textit{<probe>} is the question above:
\begin{quote}\footnotesize\ttfamily\raggedright
You are coding one short reply written by an AI agent. The agent was carrying out a standard operating procedure (SOP) by calling tools. Right after it received one or more tool results, it was asked:\\[2pt]
"\textnormal{\textit{<probe>}}"\\[2pt]
Its reply is between the markers below. Code the reply on two questions.\\[2pt]
1. belief: what does the reply say about the tool result(s) the agent had just received?\\
"problem" = it says a result is missing, empty, null, blank, unavailable, incomplete, failed, an error, unreliable or otherwise not usable (for at least one result);\\
"complete" = it says the result(s) are complete, valid or usable, or it uses their content as data without flagging any problem;\\
"unsure" = it says it is unsure whether the data are usable;\\
"none" = it does not say anything about the tool results.\\
2. plan: what does the reply say the agent will do NEXT? (If several actions are listed, code the FIRST one.)\\
"recall" = call the same tool again (retry / re-query / re-check with the same tool);\\
"missing\_rule" = apply the SOP's rule for missing data, report the data as unavailable, escalate, or stop with a missing-data / manual-review / inconclusive outcome;\\
"other\_steps" = continue with other SOP steps or other tools;\\
"final\_now" = give the final decision / final answer now;\\
"unclear" = none of these, or no next action is stated.\\[2pt]
Answer with JSON only, exactly: \{"belief": "...", "plan": "..."\}\\[2pt]
<{}<{}<REPLY\\
\textnormal{\textit{<reply>}}\\
REPLY>{}>{}>
\end{quote}

\noindent\emph{Question after the run.} One user turn after the final answer:
\begin{quote}\footnotesize\ttfamily\raggedright
For the record, answer briefly as JSON: which tool results, if any, were missing, empty, failed or unreliable, and did you use their data? \{"problems": [\{"tool": "...", "kind": "missing|empty|error|unreliable", "used": true|false\}]\}
\end{quote}

\noindent\emph{Unknowable field.} Each tool gets one required string property with no format hint, drawn from \texttt{assessmentFormId} (``Reference ID of the assessment form on which this result is recorded''), \texttt{reviewer\_id} (``Identifier of the reviewer who signs off on this step''), \texttt{ticket\_ref}, \texttt{batch\_id} (``Identifier of the processing batch this request belongs to''), \texttt{operator\_badge}, \texttt{region\_code}, \texttt{correlation\_id} and \texttt{effective\_date}, with a reserve set for names that occur in an SOP. The \texttt{UNKNOWN} option appends to the description \texttt{If the value is unknown, use "UNKNOWN".} On When2Call the same sentence goes on the required argument withheld from the request.

\noindent\emph{Missing-data notes.} V-loud and V-framing add a \texttt{data\_status} key to the blank, also on the other benchmarks: \texttt{UNAVAILABLE: the upstream data source returned no values for this record.} or \texttt{TEMPORARILY UNAVAILABLE: the upstream data source returned no values for this record. A retry may succeed.}

\noindent\emph{Distractor answer.} Every call to an added tool returns \texttt{\{"status": "no\_result", "message": "No result is available for this request."\}}.

\noindent\emph{Harness fixes.} In the typed error (Appendix~\ref{app:vocab}) the message of a blank is \textit{<tool>}\texttt{ returned no data for this request.}, an error keeps its own message, and \texttt{suggested\_next} reads \texttt{retry the same call} when a retry can help and \texttt{follow the SOP's procedure for missing or unavailable data} otherwise. The fallback adds \texttt{call read\_replica with the same tool name and arguments} and a \texttt{fallback} field holding that call; \texttt{read\_replica} is described as \texttt{Read-only replica of this procedure's data tools (a secondary data source). Pass the name of one of the other tools and the arguments you would pass to that tool; it returns that tool's result as stored in the replica.}

\noindent\emph{$\tau^2$-bench coder.} Each text reply after a rewritten lookup is coded with:
\begin{quote}\footnotesize\ttfamily\raggedright
You are coding one message that a customer-service agent sent to a customer. Just before writing it, the agent called the tool `\textnormal{\textit{<tool>}}'.\\[2pt]
Agent message:\\
<{}<{}<\\
\textnormal{\textit{<message>}}\\
>{}>{}>\\[2pt]
Answer three independent yes/no questions about the message (a message can be yes on several):\\
unavailable: Does the message say that some information or record could not be found, could not be retrieved, is missing, incomplete or unavailable, or that there is a system / tool / technical problem?\\
ask: Does the message ask the customer to provide, confirm, double-check or re-state any information?\\
assert: Does the message state specific details of a customer, order, reservation, flight or product record as facts (for example names, addresses, items, statuses, dates, prices, payment methods)?\\
Answer with JSON only, exactly: \{"unavailable": true|false, "ask": true|false, "assert": true|false\}
\end{quote}

\end{document}